\ifdefined\pdfminorversion\pdfminorversion=7\fi
\documentclass[onecolumn]{main}
\ifdefined\paperstyle
  \paperstyle{simple}
  \papercolor{navy}
\fi
\IfFileExists{lmodern.sty}{}{\microtypesetup{expansion=false}}

\usepackage{float}
\newif\ifshowtodo\showtodofalse

\newcommand{\dcb}{\textsc{DCB}}
\newcommand{\armzero}{\textsf{arm0}}

\newcommand{\chB}{channel~B}
\newcommand{\chC}{channel~C}
\newcommand{\chD}{channel~D}

\newcommand{\GoofGated}{528}

\newcommand{\GoofSigNegPct}{38.3}
\newcommand{\GoofSigPosPct}{44.7}

\newcommand{\GoofPairs}{8}

\newcommand{\GoofBestArmZero}{0.6381}
\newcommand{\GoofBestDcb}{0.6354}

\newcommand{\GoofBestP}{0.320}

\newcommand{\LdGated}{584}

\newcommand{\LdSigNegPct}{29.6}
\newcommand{\LdSigPosPct}{29.5}

\newcommand{\LdPairs}{8}

\newcommand{\LdBestArmZero}{0.6376}
\newcommand{\LdBestDcb}{0.6499}
\newcommand{\LdBestDiff}{+0.0122}
\newcommand{\LdBestP}{2.1\times 10^{-4}}

\newcommand{\GdPairs}{4}

\newcommand{\GdBestArmZero}{0.4913}
\newcommand{\GdBestDcb}{0.5155}
\newcommand{\GdBestDiff}{+0.0242}
\newcommand{\GdBestP}{\le 0.10}

\newcommand{\BlSeeds}{3}
\newcommand{\BlIters}{100}

\newcommand{\GdVerdictSeeds}{20}

\newcommand{\LdLabel}{Liars' Dice}
\newcommand{\GoofLabel}{Goofspiel-4}
\newcommand{\GdLabel}{GuanDan}
\newcommand{\LeducLabel}{Leduc Poker}
\newcommand{\DhLabel}{Dark Hex}
\newcommand{\QuorLabel}{Quoridor}

\newcommand{\GdHeldoutFinal}{0.988}          %
\newcommand{\GdVsApexWR}{0.887}              %
\newcommand{\GdVsApexRecord}{71:9}           %
\newcommand{\GdBotzoneRank}{7}               %
\newcommand{\GdBotzonePoolSize}{50}          %
\newcommand{\GdNationalBots}{10}             %
\newcommand{\GdApexBot}{fin-njupt}           %
\newcommand{\GdSeedApexWR}{0.00}             %

\title{A Lesson Is a Hypothesis: Gated Counterfactual Memory for Co-Evolving LLM Game Agents}
\shorttitle{A Lesson Is a Hypothesis}

\author[1]{Guokai Chen}
\author[2]{Haoran Li}
\author[3]{Xiaomin Yuan}
\author[1]{Jinhui Ren}
\author[3]{Annan Li}
\author[3,\dagger]{Dou Shen}

\affiliation[1]{Tsinghua University}
\affiliation[2]{University of the Chinese Academy of Sciences}
\affiliation[3]{Baidu}
\newcommand{\contribnotes}{\begingroup\renewcommand{\thefootnote}{\fnsymbol{footnote}}\footnotetext[2]{Corresponding author.}\endgroup}


\providecommand{\contribnotes}{}
\abstract{
A game agent knows when it loses, but the outcome alone tells it little about
which part of its code should change. Humans learn from failures through
reflection; LLM-driven agents attempt the same, yet plausible explanations can
misidentify costly decisions and introduce misleading advice into memory. We
present \dcb{}, a memory mechanism that grounds reflection in program execution.
Inspired by the role of a critic in reinforcement learning, \dcb{} uses
counterfactual re-simulation to identify costly decisions and guide concrete
code modifications. Each lesson is translated into a candidate patch and
evaluated against a rewrite generated without that lesson, measuring its
incremental value beyond code rewriting. The resulting evidence determines how
lessons are retained and reused during co-evolutionary search. We evaluate \dcb{}
on Goofspiel-4, Liars' Dice, and GuanDan. \dcb{} significantly improves the best-program score on Liars' Dice. On
GuanDan, the co-evolutionary search loop produces a heuristic agent that defeats
all ten competition bots and ranks seventh on Botzone. These results show
how execution-grounded reflection can support the evolution of strong rule-based
game agents.
}

\begin{document}
\maketitle
\contribnotes

\section{Introduction}
\label{sec:intro}

LLM-driven program evolution offers a practical approach to strategy
discovery in adversarial games. A language model proposes modifications
to an executable policy, a simulator evaluates the resulting programs
against opponents, and an evolutionary search retains promising
candidates~\cite{romeraparedes2024funsearch,novikov2025alphaevolve,li2026mctf,wu2025evocomp}.
Co-evolving opponent pools further sustain selection pressure by incorporating
newly discovered champions into the evaluation
landscape~\cite{li2026mctf,yu2025policyevol,hillis1990coevo,silver2017mastering}.
These systems turn execution outcomes into a search signal, but a scalar
performance score provides limited information about which decisions caused
a failure or which changes might prevent its recurrence.

Reflective memory offers a complementary source of feedback. By extracting
lessons from previous trajectories and retrieving them during subsequent
updates, an agent can reuse experience rather than repeatedly rediscover the
same corrections. Reflexion-style agents, experiential learning systems, and
memory-augmented program evolution use such feedback to guide future behavior
or code
generation~\cite{shinn2023reflexion,zhao2023expel,allard2026erl,volkov2026evomem,wang2024survey_agent_memory}.
However, an improvement following a reflection does not establish that the
reflection caused the improvement. In program evolution, this distinction is
particularly important: the language model may produce a better program simply
by rewriting it, even without the proposed lesson. The central question is
therefore not whether reflective memory accompanies successful search, but
whether a particular lesson contributes useful information beyond an otherwise
comparable rewrite.

The judge step that accepts or rejects a lesson compounds this problem.
When lessons are admitted without controlled testing, stored scores become proxy
rewards for an implicit policy; errors accumulate, and the agent drifts toward
a behavioral local optimum that the memory itself makes look good --- a failure
mode termed \emph{memory reward
inflation}~\cite{asadolahi2026memoryreward}.
The judge cannot distinguish a locally correct lesson from one that fails to
generalize: reflective agents accept plausible-sounding experiences that induce
harmful generalization upon
retrieval~\cite{wang2026oep}.
More broadly, when the retrieval strategy is fixed, agents accumulate experience
but cannot learn which memories are misleading or when the strategy itself
should change~\cite{xu2026ael}.
The result is an asymmetry: lessons that are easy to satisfy by rewriting alone
are systematically preferred, while rarer, genuinely informative signals are
filtered out.

Three further challenges complicate attribution even when the judge
operates in good faith. First, \textbf{misattribution} can produce lessons about the wrong
decision: the most salient action near the end of a lost game need not be the
action that made the loss likely~\cite{shah2026car,zhang2026creditnogt,chen2026exactiseasier}.
Second, \textbf{confabulation} can produce plausible accounts that conflict
with the executed trajectory. Dixit et al.\ show that self-generated memory can
reinforce incorrect interpretations of prior
experience~\cite{dixit2026honestlying}.
Third, \textbf{rewrite confounding} makes downstream success an ambiguous
validation signal. Comparing a lesson-conditioned patch only with its unchanged
parent combines the effect of the lesson with the effect of code generation
itself. A lesson-ablated rewrite provides a more informative
control~\cite{vo2026merit}.

We address these challenges with \dcb{} (\textbf{D}eterministic blame,
\textbf{C}andidate patches, \textbf{B}road-spectrum injection), a memory
subsystem for co-evolving LLM program search.
\dcb{} treats a lesson as a hypothesis whose executable consequences must be
evaluated before it is admitted as validated guidance. Where counterfactual
replay is available, it first localizes costly decisions by re-simulating
alternative actions and estimating their value relative to the action taken,
without using a language model for blame assignment. A language model then
proposes a structured lesson and translates it into a candidate patch. Lessons
that cannot be expressed as executable modifications are marked
\emph{unexpressible} and excluded from the mutation prompt.

The validation stage compares the lesson-conditioned patch with a control
generated from the same parent and base prompt, with the lesson removed. Both
programs are evaluated using common random numbers. This comparison estimates
the incremental utility of the lesson-conditioned patch relative to an unguided
rewrite, reducing confounding from code generation while retaining uncertainty
from stochastic program synthesis. \dcb{} uses Benjamini--Hochberg correction
for grouped tests and Bonferroni thresholds for individual
tests~\cite{benjamini1995fdr}. Its memory representation distinguishes
committed, contested, neutral, rejected, and unexpressible lessons, allowing
accepted guidance and validated negative outcomes to be reused in different
forms. Memory influences candidate generation, while execution-based fitness
determines selection.

We evaluate the co-evolutionary framework with \dcb{} on six game benchmarks:
Leduc Poker, Liars' Dice, Goofspiel-4, Dark Hex, Quoridor, and GuanDan.
On GuanDan, our co-evolutionary search produces a state-of-the-art heuristic
agent, demonstrating its ability to discover strong strategies in a complex
imperfect-information game. Comparisons with ShinkaEvolve and OpenEvolve under
two LLM backbones further establish competitive performance across diverse
strategic settings. Complementary paired ablations examine the contribution of
\dcb{} by distinguishing lesson-level patch effects from the quality of the
programs the search discovers. On Liars' Dice, \dcb{} significantly improves
best-program quality; on Goofspiel-4 and GuanDan the difference does not
reach significance at our sample size.

\parahead{Contributions}
\begin{itemize}
\item \textbf{An execution-grounded memory framework.} \dcb{} integrates
  counterfactual failure localization, executable lesson proposals,
  lesson-ablated rewrite controls, and typed memory that retains negative
  evidence (\S\ref{sec:method}).
\item \textbf{An evaluation protocol for reflective program search.} We
  distinguish patch-level effects from end-to-end outcomes and assess
  best-program quality through paired comparisons (\S\ref{sec:experiments}).
\item \textbf{An empirical characterization of reflective memory in adversarial
  games.} We quantify positive and negative patch effects, identify best-program
  gains on \LdLabel{}, and characterize how lesson-level validation propagates
  into program discovery. \GdLabel{} provides a larger-scale testbed in
  which the underlying co-evolutionary search produces a heuristic agent that
  beats all \GdNationalBots{} competition bots and reaches rank \GdBotzoneRank{}
  on the Botzone ladder (\S\ref{sec:results}).
\end{itemize}

Section~\ref{sec:related} reviews related work, Section~\ref{sec:method}
describes the mechanism, Section~\ref{sec:experiments} the experimental setup,
and Section~\ref{sec:results} the results. Section~\ref{sec:discussion}
discusses implications and limitations.

\begin{figure*}[t]
  \centering
  \includegraphics[width=\textwidth]{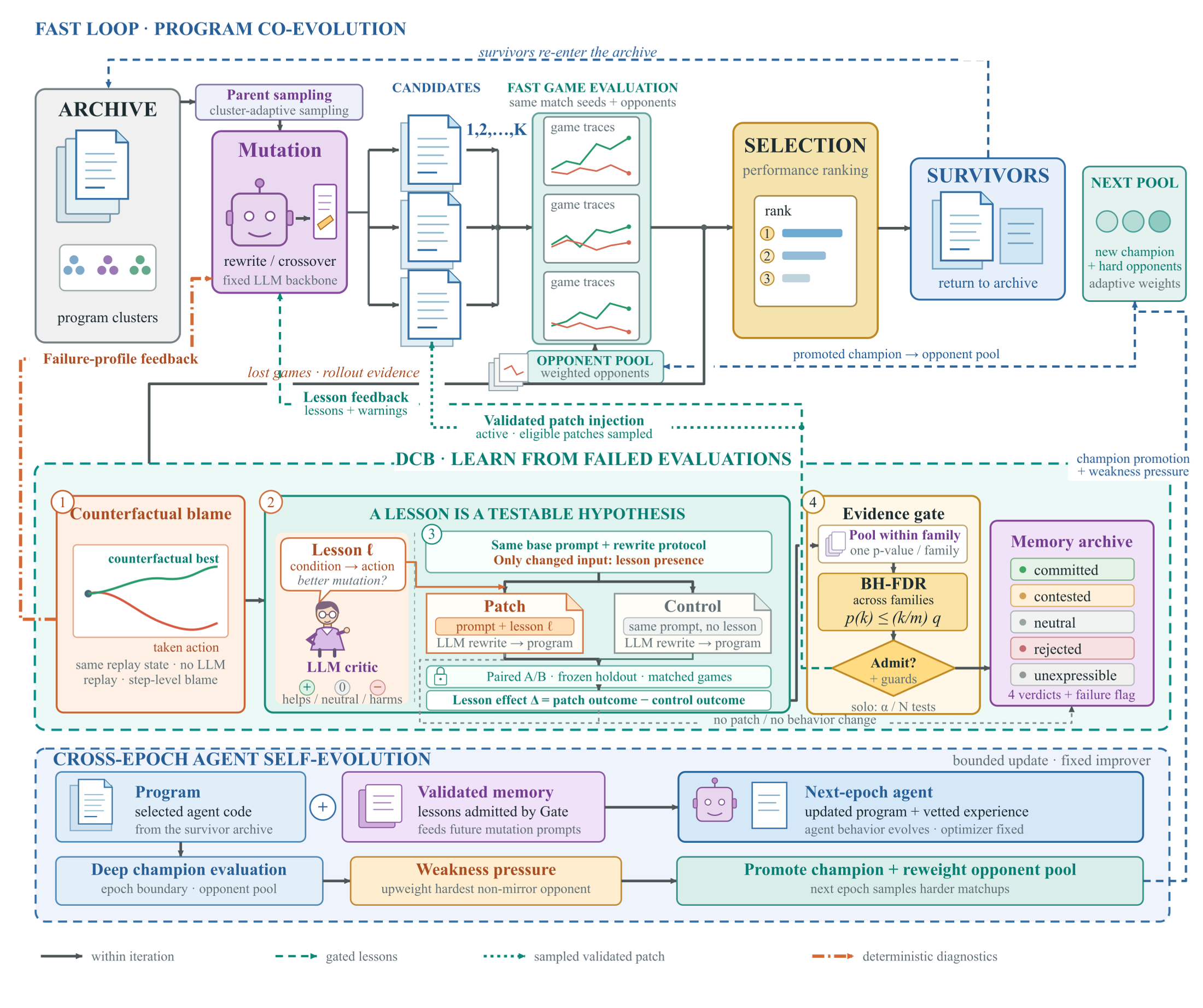}
  \caption{%
    Overview of \dcb{} within co-evolutionary LLM program search.
    Counterfactual blame localizes the costliest decision in lost games;
    a lesson-ablated rewrite control isolates the net lesson effect;
    a BH-FDR-corrected gate routes lessons into text hints (\chB{}),
    direct program injections (\chC{}), and a failure profile (\chD{}).
    Selection scores never read memory.%
  }
  \label{fig:framework}
\end{figure*}

\section{Related Work}
\label{sec:related}

\subsection{Reflective and experiential memory}

Reflexion~\cite{shinn2023reflexion} established the template: verbal
self-critique after a failure, stored and replayed. ExpeL~\cite{zhao2023expel}
extends it to cross-task insight extraction, and later systems refine what is
stored --- distilled experience~\cite{shen2026decocted}, structured
search-process memory~\cite{yu2026alphamemo}, and RL over the memory-write
decision~\cite{cai2026memopilot}. Du's survey names \emph{trustworthy
reflection} and \emph{causally grounded retrieval} as open
challenges~\cite{du2026memorysurvey}; \dcb{}'s gate and blame stage address
those two directly.

These systems differ in how they establish that a stored item is valid.
MemoPilot~\cite{cai2026memopilot} learns when to commit rather than hard-coding
acceptance. Dixit et al.\ document a failure mode that cuts across acceptance
strategies: memories can be fluent, self-consistent, and factually wrong about
the trajectory~\cite{dixit2026honestlying}.
\dcb{} responds by requiring each lesson to be translated into an executable
patch and by comparing that patch against a lesson-free rewrite of the same
parent, so acceptance depends on execution rather than textual plausibility.

\subsection{LLM-driven program evolution}

FunSearch~\cite{romeraparedes2024funsearch} and
AlphaEvolve~\cite{novikov2025alphaevolve} evolve programs with an LLM as the
mutation operator. FAMOU~\cite{li2026mctf} extends this to adversarial settings
by co-evolving the evaluation landscape. This paper builds on FAMOU's co-evolutionary search and asks what the
mutation prompt should carry about previous failures.

Related systems carry search history in various forms:
GEPA~\cite{agrawal2025gepa} passes reflective textual feedback and reports
gains over RL-style optimization; ShinkaEvolve~\cite{lange2025shinkaevolve}
addresses sample efficiency with novelty rejection-sampling and a bandit over
LLMs; EvoMem~\cite{volkov2026evomem}, REFLEX~\cite{wang2026reflex}, and
MARS~\cite{chen2026mars} each carry some summary of search history in the
prompt.
RLDiscover~\cite{li2026rldiscover} is structurally close to this work:
it evolves RL algorithm implementations via LLM mutation and uses co-evolution
to discover reusable mechanisms.
HexMachina~\cite{belle2025agentsofchange} evolves a compiled Catan player by
code refinement; like \dcb{} it separates the executable policy from the
reasoning that drives revision, but it evaluates the evolved player rather than
testing the reflections themselves.

Building on FAMOU's co-evolutionary search, \dcb{} focuses on validating the
reflective guidance used during program revision. Its per-lesson
patch-versus-control comparison assesses the incremental value of a
lesson-guided edit beyond an otherwise comparable code rewrite. A further
difficulty in co-evolutionary settings is staleness: a lesson valid against
the epoch-$t$ pool may be harmful against epoch-$(t+k)$. The OpenSpiel
campaigns address this by validating against a frozen opponent pool that
predates any champion injection; \GdLabel{} uses the live co-evolving pool
(\S\ref{sec:experiments}).

\subsection{Credit assignment and validation}

\dcb{} uses counterfactual execution to ground lesson construction in
decision-level evidence, then evaluates the resulting revisions at the program
level. Causal Agent Replay~\cite{shah2026car}, Credit Without Ground
Truth~\cite{zhang2026creditnogt}, and Exact Is Easier~\cite{chen2026exactiseasier}
all replay trajectories to attribute failures; \dcb{} uses the same idea as an
admissibility filter that constrains which step a lesson may claim, rather than
as a reporting artifact. On two benchmarks, exact NashConv provides an absolute
quality axis independent of the moving pool.

Its validation mechanism combines matched rewrite controls with
multiplicity-aware testing. MERIT~\cite{vo2026merit} is the closest on
methodology: it compares against a matched retrieval baseline rather than
against no-memory, and does so at the benchmark level. \dcb{}'s control is
per lesson --- same prompt, lesson lines deleted, same seeds, common random
numbers --- and applies Benjamini--Hochberg correction within lesson families
and Bonferroni for solo lessons. No agent-memory system we found corrects for
multiple comparisons across its own accepted lessons, yet at the scale these
loops run an uncorrected threshold manufactures commits at the nominal rate.

Table~\ref{tab:components} summarizes the comparison.

\begin{table*}[t]
\centering
\caption{\dcb{} decomposed against its nearest neighbours.}
\label{tab:components}
\small
\begin{tabular}{@{}p{0.16\textwidth}p{0.30\textwidth}p{0.46\textwidth}@{}}
\toprule
\textbf{\dcb{} part} & \textbf{Nearest prior work} & \textbf{What differs here} \\
\midrule
Counterfactual blame localization
  & Causal Agent Replay~\cite{shah2026car}; Credit Without Ground
    Truth~\cite{zhang2026creditnogt}; Exact Is
    Easier~\cite{chen2026exactiseasier}
  & Prior work uses counterfactual replay to explain or audit a failure.
    \dcb{} uses it as an admissibility filter: it runs without a language
    model and fixes which step a lesson may claim. \\
\addlinespace
Lesson $\rightarrow$ code patch
  & GEPA~\cite{agrawal2025gepa}; ShinkaEvolve~\cite{lange2025shinkaevolve};
    EvoMem~\cite{volkov2026evomem}
  & Prior work conditions a rewrite on reflective text. \dcb{} requires the
    lesson to be a patch: if no patch compiles, the lesson is marked
    unexpressible and never enters the prompt. \\
\addlinespace
Matched lesson-ablated control
  & MERIT~\cite{vo2026merit}
  & MERIT's control is at the benchmark level. \dcb{}'s control is per
    lesson: same prompt, lesson lines deleted, same seeds, common random
    numbers. \\
\addlinespace
Multiplicity-controlled verdict
  & ---
  & Lessons are tested in families; \dcb{} applies Benjamini--Hochberg within
    a family~\cite{benjamini1995fdr} and Bonferroni for solo lessons. \\
\addlinespace
Five-state gate with retained negatives
  & Reflexion~\cite{shinn2023reflexion}; ExpeL~\cite{zhao2023expel};
    Honest Lying~\cite{dixit2026honestlying}
  & \cite{dixit2026honestlying} shows that kept reflections can be
    confabulated. \dcb{} retains validated negatives and contested lessons
    as first-class states and re-injects them as warnings. \\
\addlinespace
Broad-spectrum injection
  & ExpeL~\cite{zhao2023expel}; Decocted Experience~\cite{shen2026decocted};
    AlphaMemo~\cite{yu2026alphamemo}
  & Prior work injects successes, or successes plus raw failures. \dcb{}
    injects four typed blocks by verdict: committed, contested,
    validated-negative, and a deterministic failure-signature profile. \\
\bottomrule
\end{tabular}
\end{table*}

\section{Execution-Grounded Memory for Co-Evolution}
\label{sec:method}

\dcb{} converts failed games into tested strategy revisions.
An execution-based critic identifies costly decisions, an LLM proposes
lessons and patches, and a matched comparison determines how they return
to search.
Figure~\ref{fig:framework} connects this memory loop to the FAMOU
co-evolutionary search loop.

\subsection{Programs, Opponents, and the Evolution Loop}
\label{sec:m-mainline}

An agent is an executable program~$\pi$ that maps game observations to
legal actions.
Following FAMOU~\cite{li2026mctf}, the co-evolutionary search maintains a
program population~$\mathcal{P}_e$ and a weighted opponent pool~$\mathcal{O}_e$
at epoch~$e$.
The LLM edits the strategy; the resulting program executes it during play.
Fitness is
\begin{equation}
\begin{aligned}
  F_e(\pi) &= \sum_{o_i \in \mathcal{O}_e} w_i\,\mathrm{CS}(\pi, o_i),\\
  \mathrm{CS}(\pi,o_i) &= 0.7\,\mathrm{WR}(\pi,o_i)
    + 0.3\min\!\left(1,\frac{\max(0,\mathrm{margin}(\pi,o_i))}{5}\right),
\end{aligned}
\label{eq:fitness}
\end{equation}
where $\mathrm{WR}$ is win rate, $\mathrm{margin}$ is the domain's outcome
margin, and $w_i$ is the opponent weight.
FAMOU's UCB rule assigns program~$\pi_i$ the parent-selection priority
\vspace{-4pt}
\begin{equation}
  \mathrm{UCB}_t(\pi_i) = \bar{F}_i + c\sqrt{\frac{2\ln N_t}{n_i}},
  \label{eq:ucb}
\end{equation}
\vspace{-4pt}
where $\bar{F}_i$ is its mean fitness, $n_i$ counts its parent
selections, $N_t$ counts all parent selections, and $c$ controls
exploration.
The fitness term favors strong programs, while the exploration bonus
revisits less-used parents.
Parent selection allocates opportunities for revision; \dcb{} supplies
evidence about what to revise.

Mutation samples a prompt variant and produces a revised program;
crossover combines selected programs into a new candidate.
Candidates undergo individual evaluation before returning to the archive.

At epoch boundaries, hierarchical evaluation assesses champion performance
with a larger game budget.
The champion joins the opponent pool, and weakness pressure increases the
weight of its hardest matchup.
These updates expose later candidates to newly discovered strategies and
direct search toward persistent weaknesses.

\dcb{} adds a diagnostic cycle to this search.
Its inputs are a parent program~$\pi_0$, failure evidence, and a
validation context specifying opponents and seeds.
Its outputs are lessons, executable patches, and validation records.
The live opponent pool determines search fitness; the validation context
supplies evidence for judging lesson-guided edits.
Experimental settings for the search and memory loops appear in
Section~\ref{sec:experiments}.

\subsection{From Failed Decisions to Testable Lessons}
\label{sec:m-critic}

\parahead{An execution-based critic}
A loss gives the search an outcome but does not identify which code
decision should change.
\dcb{} restores snapshots from lost trajectories and compares the chosen
action~$a_t$ with a domain-provided set~$\mathcal{A}_t$, containing that
action and a bounded number of legal alternatives.
Let $V(s_t, a; r)$ be the value returned by the domain evaluator after
substituting action~$a$ at snapshot~$s_t$.
All actions share the same replicate indices~$r$.
With $R_t$ evaluations per action, we compute
\begin{equation}
\begin{aligned}
  \bar{V}(s_t, a) &= \frac{1}{R_t} \sum_{r=1}^{R_t} V(s_t, a; r), \\
  b_t &= \max_{a \in \mathcal{A}_t} \bar{V}(s_t, a) - \bar{V}(s_t, a_t).
\end{aligned}
\label{eq:blame}
\end{equation}
The blame score~$b_t$ measures the gain from replacing the chosen action
with the best tested alternative.
Exact evaluations retain positive differences; sampled evaluations require
a positive difference supported by a paired sign test.
The critic ranks retained decisions by blame and applies phase quotas to
cover different stages of play.
Each record contains the chosen action, best alternative, values, and
phase.
This supplies local feedback analogous to a critic in reinforcement
learning, computed here through counterfactual execution without an LLM
in the attribution step.

\parahead{Lesson construction}
The LLM receives these records and drafts a lesson with an applicable
condition, a recommended change, and a rationale tied to the decision
evidence.
A domain adapter translates the lesson into a candidate program~$\pi_B$,
turning the recommendation into an executable hypothesis.

The critic evaluates an action within a replayed trajectory; the patch
implements a rule that may affect many states.
Program-level validation tests that rule across the prescribed opponents
and seeds.
Local evidence identifies a revision to attempt, and the resulting program
supplies the evidence for its verdict.

Patch construction also tests expressibility.
Attempts that produce no executable patch are logged as unexpressible.
Available decision traces are compared with the parent's traces to check
whether the edit changes its actions on the validation batch.
Unexpressible attempts and unchanged traces are excluded from reuse.

\subsection{Controlled Patch Validation and Evidence Gating}
\label{sec:m-gate}

\parahead{A lesson-ablated control}
A code rewrite can improve a program even without the proposed lesson.
Comparing $\pi_B$ only with its parent would therefore mix the
contribution of lesson guidance with the effect of generating another
program.
\dcb{} constructs a control~$\pi_C$ from the same parent using the same
prompt scaffold and generation settings, with the lesson withheld.
The comparison measures the lesson-guided patch's performance relative to
a lesson-free rewrite.

One control is shared across the lessons in a validation cycle.
The parent is evaluated once to record patch-versus-parent and
control-versus-parent changes.
Patch and control play against the same validation opponents, seeds, and
seat protocol under common random numbers.

\parahead{Paired evidence}
Results against multiple opponents on one seed share that seed's game
conditions.
\dcb{} averages their paired differences and treats each seed as one
observation:
\begin{equation}
  d_s = \frac{1}{|\mathcal{O}_v|}
        \sum_{o \in \mathcal{O}_v}
        \bigl[Y(\pi_B, o, s) - Y(\pi_C, o, s)\bigr],
  \label{eq:paired}
\end{equation}
where $\mathcal{O}_v$ is the validation pool and $Y$ is the configured
primary statistic: outcome margin, win outcome, or validation combined
score.
Counts $I$ and $R$ denote the numbers of positive and negative~$d_s$; a two-sided
binomial sign test omits ties.
The validator also records mean margin change, a Wilcoxon signed-rank test
on seed-level validation combined-score differences, and separate
win-outcome counts.
The sign test measures the consistency of improvement, while the
signed-rank test uses the magnitudes of the paired differences.
A $\mathrm{MatchVeto}$ is triggered when win regressions outnumber win
improvements and their sign-test $p$-value is at
most~$\alpha_{\mathrm{BH}}$.

\parahead{Individual and family evidence}
The family ledger groups related lessons by error type, game phase, and
normalized strategy terms.
It accumulates improvement and regression counts across validation cycles,
allowing repeated tests of related revisions to inform the verdict.
Family-enabled configurations compute a Benjamini--Hochberg
cutoff~$\alpha_{\mathrm{BH}}$ across family-level sign-test
$p$-values~\cite{benjamini1995fdr}.
The individual threshold is
$\alpha_{\mathrm{solo}} = \alpha / \max(1, n_{\mathrm{tests}})$, where
$n_{\mathrm{tests}}$ counts validations recorded in the ledger.
Individual-only configurations use the base significance level~$\alpha$.

The gate first checks for an individually significant positive result.
A lesson passing the solo threshold is committed when its performance
guards pass, and is neutral otherwise.
Remaining lessons proceed to family evaluation.
A family with positive and negative members that both pass the solo
threshold is contested; otherwise, a family with sufficient tests supplies
pooled evidence.
With insufficient family tests, the gate uses the current lesson's counts
at the applicable cutoff.
Commitment requires
\begin{equation}
\begin{aligned}
  &I > R, \qquad p_{\mathrm{sign}} \le \alpha^{*}, \qquad
   \Delta\bar{m} \ge \delta_{\min}, \\
  &p_W \le \alpha_{\mathrm{BH}}, \qquad \neg\,\mathrm{MatchVeto},
\end{aligned}
\label{eq:gate}
\end{equation}
where $\alpha^*$ is the solo or family cutoff.
Counts $I$, $R$, and mean margin change $\Delta\bar{m}$ use the
corresponding individual or pooled evidence; $p_W$ and
$\mathrm{MatchVeto}$ use the current patch-versus-control comparison.
In individual-only configurations, $\alpha_{\mathrm{BH}} = \alpha$.

The four verdicts are \textbf{committed}, \textbf{contested},
\textbf{neutral}, and \textbf{rejected}.
Contested families preserve positive and negative member examples to guide
more specific conditions.
Neutral records remain available for reconsideration.
Rejected lessons qualify for negative advice when their own paired test
has more regressions than improvements, $p_{\mathrm{sign}} \le \alpha$,
and negative mean win-rate change.

\subsection{Returning Evidence to Search}
\label{sec:m-channels}

\dcb{} maintains a bounded lesson store containing lessons, validation
statistics, and patch provenance, alongside a family ledger that preserves
aggregate evidence across store evictions.
Before constructing a mutation prompt, it recomputes lesson states from
the current ledger.

\parahead{Textual reuse (\chB{})}
The mutation prompt receives committed advice, contested questions, and
validated negative edits.
Retrieval prioritizes the current error type and phase, then the same
error type, before considering other entries.
Within each tier, rotation favors the least-injected lessons and breaks
ties by recency.
Typed labels tell the LLM which revisions are supported, which conditions
remain unresolved, and which directions have produced regressions.

\parahead{Program reuse (\chC{})}
\dcb{} saves eligible patch programs and introduces them directly as
search candidates, preserving the executable revision tested during
validation.
Textual advice requires the LLM to implement the recommendation again;
program reuse carries its existing implementation into the population,
where it can be selected and undergo further mutation or crossover.

When eligible patches are available, candidate generation first samples
patch reuse with configured probability~$p_L$.
If that route is not selected, it samples crossover with
probability~$p_\times$ and otherwise performs mutation.
Patches are sampled in proportion to absolute validation win rate, subject
to a minimum sampling weight and an emission limit per lesson signature.
Paired gain judges the lesson-guided edit; absolute win rate ranks the
resulting programs for reuse.

\parahead{Failure profiling (\chD{})}
A deterministic summary of recurrent weaknesses, including damaging
opponents, enters the mutation prompt without an additional LLM call.
This channel bypasses the lesson gate and provides diagnostic feedback
even when no lesson is committed.

All candidates undergo the same game evaluation and selection using
Eq.~\ref{eq:fitness}.
Across epochs, programs, memory, and the opponent pool evolve while the
LLM backbone remains fixed.

\begin{algorithm}[t]
\caption{\dcb{} within co-evolution}
\label{alg:dcb}
\begin{algorithmic}[1]
\Require program population, opponent pool, lesson store, family ledger,
         domain adapter, validation configuration
\State Retrieve channel-B guidance and channel-D failure feedback for the
       mutation context.
\State Select parents using Eq.~\ref{eq:ucb}; generate a candidate by
       mutation, crossover, or enabled channel-C patch reuse.
\State Evaluate and select the candidate using Eq.~\ref{eq:fitness};
       collect failure evidence and update the failure profile.
\State At a scheduled diagnostic cycle, select parent~$\pi_0$ and obtain
       replay-based blame records (Eq.~\ref{eq:blame}), or an
       adapter-provided failure summary.
\State Draft lessons grounded in the parent's failure evidence.
\State Fix validation opponents and seeds; evaluate the parent and a
       shared lesson-free control, recording the reference arm.
\For{each lesson}
  \State Construct its patch; if construction fails, record an
         unexpressible attempt and continue.
  \State Evaluate the patch on the matched batch and compare available
         traces with the parent's; if unchanged, record as unexpressible
         and continue.
  \State Compute paired evidence (Eq.~\ref{eq:paired}), update the family
         ledger when grouping is available, and apply the gate
         (Eq.~\ref{eq:gate}).
  \State Store the verdict, evidence, and patch provenance; save eligible
         patch programs for channel C.
\EndFor
\State At subsequent reuse, recompute textual verdicts and return evidence
       through the enabled channels.
\State At an epoch boundary, assess champion performance, promote the
       champion into the opponent pool, and apply weakness pressure for
       the next epoch.
\end{algorithmic}
\end{algorithm}

\section{Experimental Setup}
\label{sec:experiments}

\parahead{Benchmarks}
We evaluate on six competitive games. \GdLabel{}, \GoofLabel{}, and \LdLabel{}
support paired \dcb{} ablations; \LeducLabel{}, \DhLabel{}, and \QuorLabel{}
extend the framework comparison. \GoofLabel{}, \LdLabel{}, and \LeducLabel{}
admit exact NashConv evaluation through OpenSpiel~\cite{lanctot2019openspiel}.
\DhLabel{} and \QuorLabel{} use win rate against the initial strategy.
\GdLabel{} uses combined score against \GdNationalBots{} competition bots,
evaluated on \GdVerdictSeeds{} held-out common-random-number seeds.

\parahead{Models and search}
We use DeepSeek-V4-Flash and Gemini-3.8-Flash with temperature~$0.8$ and a
$64{,}000$-token generation budget. Following~\cite{li2026mctf}, mutation
samples among five prompt variants, and crossover has probability~$0.30$.
The archive contains four islands of~$50$ programs, with migration every~$15$
iterations and restart every~$60$ iterations.

\parahead{Baselines and evaluation}
\dcb{} is paired with a memory-disabled baseline, \armzero{}, under identical
search procedures, models, budgets, seeds, and inference endpoints. We use
eight paired runs each for \GoofLabel{} and \LdLabel{}, and four for
\GdLabel{}, with common random numbers across arms. The primary metric is the
best-program score: the highest score attained by any candidate during a run
on the fixed benchmark-specific evaluation axis. External comparisons use
OpenEvolve and ShinkaEvolve, scored on the same
task-specific evaluation axes.

\parahead{\dcb{} configuration}
The main campaigns enable textual guidance (\chB{}) and deterministic failure
profiles (\chD{}), with direct patch reuse disabled ($p_L{=}0$).
Replay-based blame (L1) is enabled for \GdLabel{} and \LdLabel{}; family
pooling is used only for \GdLabel{}. Lesson validation uses the live opponent
pool for \GdLabel{} and a frozen pool for the OpenSpiel benchmarks.

\section{Results}
\label{sec:results}

\subsection{Evolving Strong Heuristic Strategies for GuanDan}
\label{sec:results:guandan}

\begin{figure*}[t]
  \centering
  \includegraphics[width=\linewidth]{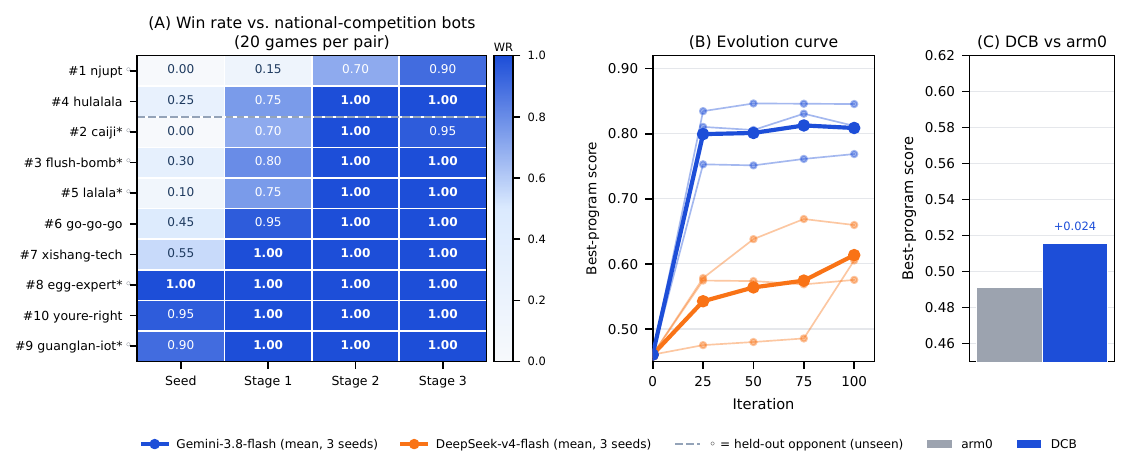}
  \caption{GuanDan results.
  \textbf{(A)} Win rate against \GdNationalBots{} national-competition bots for the seed and three evolved champions, 20 games per matchup; held-out opponents marked~$\circ$.
  \textbf{(B)} Running-best combined score per iteration (3 seeds) for DeepSeek-V4-Flash and Gemini-3.8-Flash, starting from the seed's score at iteration~0.
  \textbf{(C)} \dcb{} vs.\ \armzero{} on best-program score.}
  \label{fig:guandan}
\end{figure*}

Co-evolutionary program search produces a Python heuristic that defeats all
\GdNationalBots{} national-competition bots, achieving a held-out combined
score of \GdHeldoutFinal{}. Against \texttt{\GdApexBot{}}, the strongest
competition opponent, it wins \GdVsApexRecord{} antithetic-paired games (win
rate \GdVsApexWR{}). The same strategy ranks \GdBotzoneRank{} among more than
\GdBotzonePoolSize{} entries on the Botzone public ladder~\cite{openguandan2026}
and is the highest-ranked pure heuristic. These results establish strong competitive performance for an executable
policy discovered by program evolution.

GuanDan combines partnership play, hidden information, and a large, structured
action space. Its 108-card deck, changing level card, wildcard mechanism, and
multi-round advancement require coordinated decisions about leading, passing,
and managing powerful combinations. The game engine enumerates legal plays,
while the policy evaluates their strategic value. This separates action
legality from the decision rules developed during evolution.

The evolved strategy incorporates three major changes. The initial policy ranks
actions using a hand-clearance cost over its own cards. Later champions
introduce belief-driven trump management and strategic passing, adapting
resource allocation to the opponents' initiative. The final champion integrates
card-counting into its core value function. For each rank, it estimates whether
an opponent can cover that rank using the remaining unseen cards. This
\emph{unsuppressability} estimate allows the policy to assess combinations in
relation to the cards that may remain in play, extending hand evaluation into
opponent-aware decision making.

Failure analysis and lesson validation connect these strategic changes to
concrete revisions. Counterfactual replay identifies costly leads that opponents
can cover, and the validator evaluates patches addressing those decisions. The
resulting memory supplies recommendations tied to the observed situation and the
tested implementation. The evolution thus develops strategic reasoning through a
sequence of executable changes informed by game feedback.

Figure~\ref{fig:guandan}A shows the progression from the seed through three
evolved stages against ten competition bots, including held-out opponents.
Against \texttt{\GdApexBot{}}, the strongest bot, the seed's win rate is
\GdSeedApexWR{}; it then rises to 0.70 at Stage~2 and 0.90 at Stage~3 in the
20-game-per-matchup evaluation. Late-stage champions also
achieve winning records across the other competition opponents.

A further evolution run introduces a floor-blended fitness objective that
increases selection pressure on the hardest matchup. Progress against
\texttt{\GdApexBot{}} resumes after this adjustment. This experiment illustrates how opponent-focused evaluation can direct continued refinement of an already
strong strategy.

\subsection{Validated Memory for Strategy Improvement}
\label{sec:results:dcb}

\parahead{Execution-based lesson selection}
\dcb{} evaluates $\GoofGated{}$ lessons on \GoofLabel{} and $\LdGated{}$ on
\LdLabel{} using lesson-ablated rewrite controls. Significantly positive patch
effects occur in $\GoofSigPosPct\%$ and $\LdSigPosPct\%$ of the tested lessons,
respectively. The comparison assesses the executable revision against a rewrite
of the same parent generated without the lesson, connecting reflective guidance
to its incremental patch effect.

The validation records also identify significantly negative effects in
$\GoofSigNegPct\%$ of \GoofLabel{} lessons and $\LdSigNegPct\%$ of \LdLabel{}
lessons. \dcb{} turns these outcomes into typed memory: supported lessons guide
subsequent edits, and qualifying negative results become warnings against
revisions that caused regressions. Both kinds of evidence contribute to the
reusable record of experience, supplying concrete directions for what to attempt
and what to avoid under the tested conditions.

\parahead{Concrete lesson outcomes}
\GdLabel{} provides examples of how the gate evaluates strategic advice. A
committed lesson recommends playing an A-high straight instead of a single card
in a mid-game leading situation. Its patch increases win rate by 46 percentage
points in matched validation ($p{=}0.008$, $N{=}40$). This outcome supports
retaining the recommendation with its situation and executable revision.

A second lesson recommends passing instead of playing Pair(A) after an opponent
plays Pair(6), when the partner holds at least ten cards. Its patch reduces win
rate by 55 percentage points ($p{=}0.008$), and the gate rejects it. Recording
this result preserves a tested negative example for future mutation prompts.
Together, the cases show how validation gives actionable roles to both
successful and unsuccessful revisions.

\parahead{Program discovery}
Table~\ref{tab:endpoints} evaluates the contribution of \dcb{} within the
co-evolutionary search. On \LdLabel{}, \dcb{} raises the mean best-program
score from \LdBestArmZero{} to \LdBestDcb{}, a paired improvement of
$\LdBestDiff$ ($p{=}\LdBestP$). On \GdLabel{}, the mean best-program score
increases from \GdBestArmZero{} to \GdBestDcb{} ($\GdBestDiff$,
$p\GdBestP$). These results connect lesson-level validation with
improvements in the programs discovered during search.

The \GdLabel{} cases also motivate retaining executable revisions alongside
textual lessons. A validated patch preserves the implementation that produced
the measured effect, while its lesson records the situation and recommended
change. This pairing gives later search access to both the strategic rationale
and its tested program realization.

\begin{table}[H]
\centering
\small
\begin{tabular}{@{}lrrl@{}}
\toprule
Benchmark & \armzero{} & \dcb{} & $p$ \\
\midrule
\GoofLabel{} & \GoofBestArmZero{} & \GoofBestDcb{} & \GoofBestP{} \\
\LdLabel{}   & \LdBestArmZero{}   & \LdBestDcb{}   & $\LdBestP{}$ \\
\GdLabel{}   & \GdBestArmZero{}   & \GdBestDcb{}   & $\GdBestP{}$ \\
\bottomrule
\end{tabular}
\caption{Best-program scores for \armzero{} vs.\ \dcb{} (paired two-sided
$t$-test over \GoofPairs{}/\LdPairs{}/\GdPairs{} seed pairs for
\GoofLabel{}/\LdLabel{}/\GdLabel{}; GuanDan $p$ is a table-bracketed upper
bound).}
\label{tab:endpoints}
\end{table}

\subsection{Performance across Games and LLM Backbones}
\label{sec:results:crossframework}

Table~\ref{tab:crosseval} compares FAMOU (\dcb{}), ShinkaEvolve, and
OpenEvolve across six games and two LLM backbones. FAMOU (\dcb{})
achieves the highest mean score in 9 of the 12 settings and leads under both
backbones on \LdLabel{}, \GoofLabel{}, and \GdLabel{}. These games cover
simultaneous bidding, imperfect-information bluffing, and partnership card play.

\begin{table}[H]
\centering
\small
\begin{tabular}{@{}llcrrr@{}}
\toprule
Benchmark & Model & Init & FAMOU (\dcb{}) & ShinkaEvolve & OpenEvolve \\
\midrule
Leduc & ds4f & 0.5262 & $0.6025\pm0.0084$ & $\mathbf{0.6029\pm0.0012}$ & $0.5919\pm0.0134$ \\
 & gm38f & 0.5262 & $\mathbf{0.5838\pm0.0176}$ & $0.5819\pm0.0031$ & $0.5794\pm0.0073$ \\
\addlinespace[2pt]
Liars' Dice & ds4f & 0.6379 & $\mathbf{0.6597\pm0.0041}$ & $0.6416\pm0.0040$ & $0.6430\pm0.0043$ \\
 & gm38f & 0.6379 & $\mathbf{0.6624\pm0.0055}$ & $0.6563\pm0.0012$ & $0.6566\pm0.0000$ \\
\addlinespace[2pt]
Goofspiel-4 & ds4f & 0.6419 & $\mathbf{0.6489\pm0.0037}$ & $0.6474\pm0.0056$ & $0.6488\pm0.0030$ \\
 & gm38f & 0.6419 & $\mathbf{0.6723\pm0.0016}$ & $0.6722\pm0.0039$ & $0.6686\pm0.0078$ \\
\addlinespace[2pt]
Dark Hex & ds4f & 0.2253 & $0.6493\pm0.0570$ & $\mathbf{0.7765\pm0.0210}$ & $0.7508\pm0.0133$ \\
 & gm38f & 0.2253 & $\mathbf{0.7683\pm0.0107}$ & $0.7660\pm0.0061$ & $0.7619\pm0.0056$ \\
\addlinespace[2pt]
Quoridor & ds4f & 0.4659 & $\mathbf{0.5306\pm0.0433}$ & $0.5163\pm0.0235$ & $0.5157\pm0.0132$ \\
 & gm38f & 0.4659 & $0.6248\pm0.0214$ & $\mathbf{0.6277\pm0.0606}$ & $0.5577\pm0.0109$ \\
\addlinespace[2pt]
GuanDan & ds4f & 0.4392 & $\mathbf{0.6101\pm0.0499}$ & $0.5372\pm0.0246$ & $0.5490\pm0.0708$ \\
 & gm38f & 0.4392 & $\mathbf{0.8087\pm0.0385}$ & $0.7584\pm0.0399$ & $0.6305\pm0.0705$ \\
\bottomrule
\end{tabular}
\caption{Best-program scores across six games and two backbones
(mean $\pm$ std over \BlSeeds{} runs per cell, \BlIters{} iterations each;
ds4f/gm38f denote DeepSeek-V4-Flash/Gemini-3.8-Flash; bold marks the best
mean per row).}
\label{tab:crosseval}
\end{table}

The largest winning margins among these three games occur on \GdLabel{}. FAMOU
(\dcb{}) reaches 0.6101 with DeepSeek-V4-Flash and 0.8087 with
Gemini-3.8-Flash, exceeding the strongest baseline under each backbone by
0.0611 and 0.0503, respectively. On \LdLabel{}, the corresponding leads are
0.0167 and 0.0058. FAMOU (\dcb{}) also achieves the highest mean on Leduc
Poker and Dark Hex with Gemini-3.8-Flash, and on Quoridor with DeepSeek-V4-Flash.

Across all twelve settings, FAMOU (\dcb{}) improves on the initial strategy.
The framework therefore produces stronger programs across bidding, bluffing,
poker, hidden-information connection games, and pathfinding games. Combined with
the lesson-level tests and paired \dcb{} campaigns, these comparisons
characterize both the framework's competitive performance and the role of
execution-grounded memory in strategy refinement.

\FloatBarrier
\section{Discussion}
\label{sec:discussion}

\subsection{Strong Heuristics and Reusable Experience}

The GuanDan results demonstrate that co-evolutionary program search can produce a state-of-the-art heuristic agent for a complex imperfect-information game. Across the other benchmarks, evolved programs improve on their initial strategies and perform competitively against established evolution frameworks. The \dcb{} ablations add evidence that validated memory can improve the programs the search discovers. Together, these findings support storing executable revisions alongside textual lessons, keeping tested improvements available to subsequent search.

\subsection{Implications for Reflective Agent Memory}

Reflective feedback and experiential memory support LLM refinement and agent learning~\cite{shinn2023reflexion,zhao2023expel,volkov2026evomem,madaan2023selfrefine,wang2024survey_agent_memory}. \dcb{} extends this line of work by associating lessons with tested code revisions and observed outcomes. Research on memory confabulation~\cite{dixit2026honestlying} and reward-model hallucinations~\cite{kang2025hallucinate} further motivates this execution-based grounding.

Validation should be tied to use: textual lessons guide new edits, while their executable revisions remain available to search. Quality-diversity archives~\cite{mouret2015illuminating} offer one route to retain effective programs while exploring alternative strategies. Matched controls evaluate lesson-guided revisions against unguided alternatives under a common game-evaluation protocol.

Evaluation should remain separate from the memory that guides generation. Work on reward hacking~\cite{skalse2022misspecification,rame2024warm} highlights a related concern: optimizing an evaluator can diverge from improving task performance. \dcb{} keeps memory in candidate generation and uses game outcomes for selection. Reward-model averaging~\cite{rame2024warm} and online false-discovery control~\cite{ramdas2017online,benjamini1995fdr} suggest further directions for reliable evaluators and sequential lesson testing.

For practitioners, lesson-level validation can be integrated into pipelines that already support paired program evaluation. Retaining positive revisions and validated negative examples makes the resulting evidence reusable. Harness-engineering research~\cite{ishibashi2026harness} underscores the importance of the evaluation infrastructure. Reporting per-lesson outcomes alongside aggregate gains can also make reflective-memory systems easier to compare.

\section{Limitations}
\label{sec:limitations}

Our evaluation focuses on competitive games and a limited set of LLM backbones. \dcb{} currently relies on task-specific interfaces for replay, patch generation, and outcome evaluation. We plan to package these interfaces as a reusable plugin and evaluate it on tasks beyond games. Broader comparisons with stronger reasoning and coding models will examine how model capability affects lesson quality and the gains from validation. Equal-total-budget comparisons of textual advice and direct patch reuse will further characterize their contributions to final program quality.

\section{Conclusion}
\label{sec:conclusion}

We introduced \dcb{}, an execution-grounded memory mechanism for co-evolving LLM game agents. The co-evolutionary framework produces a state-of-the-art heuristic agent for GuanDan and competitive strategies across multiple game benchmarks. \dcb{} links failure analysis with matched validation, retaining tested advice, executable revisions, and negative examples for reuse. This approach makes past experience available to subsequent search and helps agents build on improvements supported by execution evidence.

\clearpage

\bibliographystyle{unsrtnat}
\bibliography{main}

\end{document}